\documentclass[letterpaper,10pt,conference]{ieeeconf}

\IEEEoverridecommandlockouts

\usepackage[T1]{fontenc}
\usepackage{amsmath,amssymb}
\usepackage{graphicx}
\usepackage{booktabs}

\title{\LARGE\bfseries
HumanWay: Human-Centric Social Reasoning and Trajectory-Guided Planning for Zero-Shot Vision-and-Language Navigation in Dynamic Multi-Human Environments
}

\author{
    Liang Zhou$^{1}$,
    Zhuozhu Jian$^{1}$,
    Caojun Guo$^{1}$,
    Kangkang Dong$^{1}$,
    Houde Liu$^{1,*}$%
    \thanks{$^{*}$Corresponding author: Houde Liu.}%
    \thanks{$^{1}$Liang Zhou, Zhuozhu Jian, Caojun Guo, Kangkang Dong,
    and Houde Liu are with Tsinghua Shenzhen International
    Graduate School, Tsinghua University, Shenzhen, China.}%
}

\begin{document}

\maketitle
\thispagestyle{empty}
\pagestyle{empty}

\begin{abstract}
Vision-and-Language Navigation (VLN) typically assumes approximately static environments, whereas humans in real indoor scenes may act both as dynamic obstacles and task-relevant targets specified by language instructions. Dynamic VLN therefore requires not only safe collision avoidance, but also consistent association between human activity semantics, future motion, and executable navigation decisions. Existing zero-shot VLN methods often treat human understanding, motion prediction, and navigation execution as separate stages, making such semantic--motion coupling difficult.To address this issue, we propose \textbf{HumanWay}, a zero-shot human-aware VLN framework for dynamic multi-human environments. \textbf{Predictive Human-Centric Social Reasoning (PHSR)} integrates human activity semantics, spatial relations, and anticipated motion into a human-centric social representation, which is further transformed into executable human-related waypoints for high-level MLLM decision making. \textbf{Trajectory-Guided Human-Aware Planning (TG-HAP)} couples temporally consistent human-motion prediction with prediction-aware planning, enabling the robot to anticipate future robot--human conflicts and adapt local navigation behavior while preserving the high-level semantic objective. Experiments on HA-VLNCE show that HumanWay improves the success rate by \textbf{20\%}, while reducing the collision rate and total collision rate by \textbf{65\%} and \textbf{93\%}, respectively.
\end{abstract}

\section{Introduction}
\label{sec:introduction}

Vision-and-Language Navigation (VLN) aims to enable embodied agents to
navigate toward task goals in unseen environments by following natural-language
instructions~\cite{krantz2020vlnce}. Recent advances in vision-language
models and Multimodal Large Language Models (MLLMs) have substantially
improved scene understanding, long-horizon reasoning, and zero-shot
generalization~\cite{zhou2024navgpt,zhou2024navgpt2,chen2024mapgpt,
qiao2025opennav,shi2025smartway}. However, most existing VLN methods
still assume approximately static environments, whereas real indoor spaces
are often shared with humans who continuously move and perform diverse
activities~\cite{li2024havln,dong2026havln2}.

\begin{figure}[t]
    \centering
    \includegraphics[width=\linewidth]{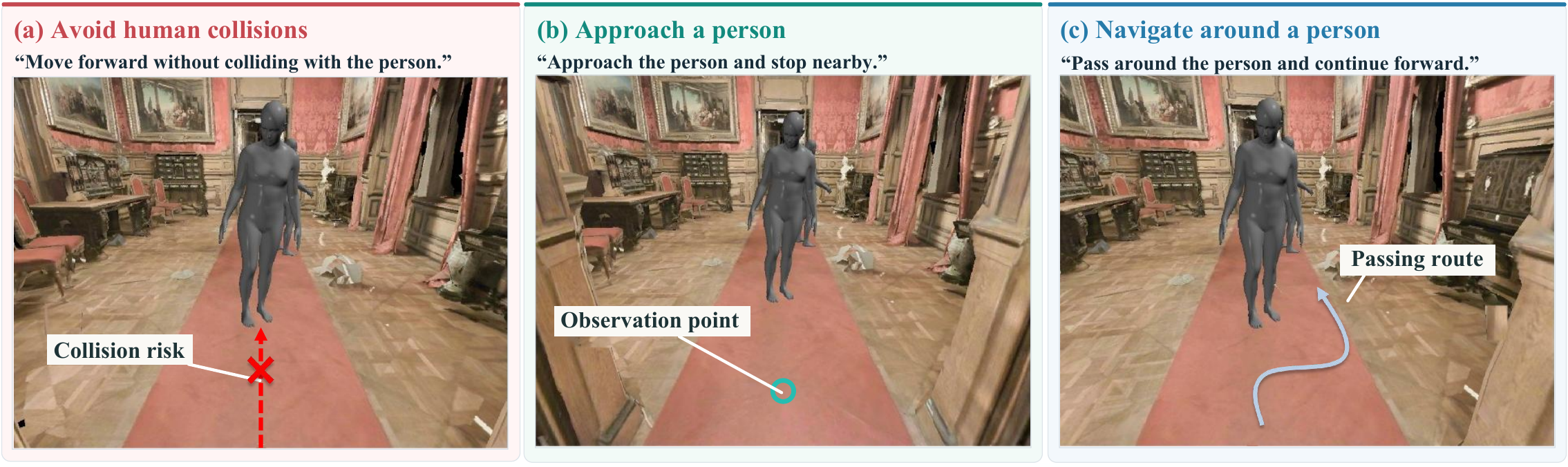}
    \caption{
Representative human-aware navigation requirements in
HA-VLNCE~\cite{dong2026havln2}:
(a) avoiding human collisions,
(b) approaching an instruction-relevant person, and
(c) navigating around a person while continuing toward the goal.
Paths and interaction points are illustrative.
}
    \label{fig:havln_intro}
    \vspace{-6mm} 
\end{figure}

Dynamic humans introduce challenges beyond conventional obstacle avoidance.
A person may be a moving obstacle that constrains safe navigation, but may
also be the semantic target referred to by an instruction. For example, a
robot may need to approach a person drinking coffee, avoid a pedestrian
crossing its route, or continue past a task-relevant person toward a distant
goal. Consequently, dynamic VLN requires the agent to jointly reason about
\emph{who is relevant to the instruction}, \emph{where that person is likely
to move}, and \emph{how the robot should act accordingly}. As illustrated in
Fig.~\ref{fig:havln_intro}, human semantics and human motion may therefore
simultaneously affect both task completion and navigation safety.

\begin{figure*}[t]
    \centering
    \includegraphics[width=\linewidth]{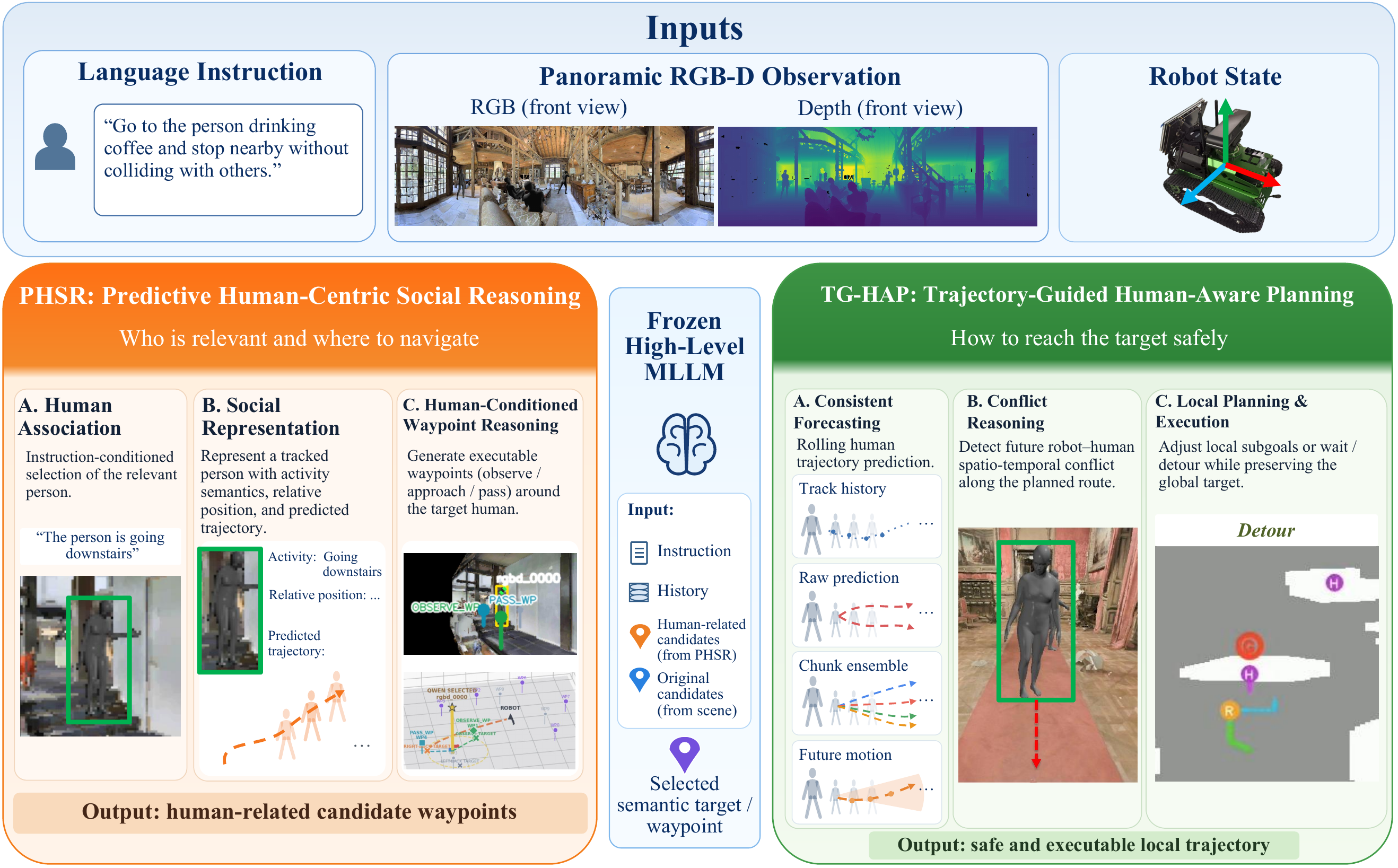}
    \caption{
    Overview of HumanWay.
    PHSR associates instructions with tracked people and converts activity
    semantics, spatial relations, and anticipated motion into human-conditioned
    waypoint candidates. The zero-shot high-level MLLM selects from these and
    the original scene-based candidates. TG-HAP provides temporally consistent
    human forecasts to both PHSR and local planning, anticipating robot--human
    conflicts and adapting local motion while preserving the selected goal.
    }

    \label{fig:humanway_overview}
    \vspace{-6mm} 
\end{figure*}

Existing zero-shot and human-aware VLN methods do not fully address this
coupling. Most zero-shot approaches primarily reason over static scene
semantics and navigable candidates, while human-aware methods typically use
human information as additional semantic cues or reactive safety
constraints~\cite{li2024havln,xu2026hcsg,chen2026socialnav}. Such
factorized treatment creates two limitations. First, activity semantics,
spatial relations, and future motion are not explicitly organized around the
same task-relevant human, making it difficult to convert human understanding
into executable spatial decisions. Second, reactive execution based on
current human states cannot explicitly anticipate future robot--human
trajectory conflicts, while high-level semantic targets and low-level motion
adaptation are often handled separately.

To address these limitations, we propose \textbf{HumanWay}, a zero-shot
human-aware VLN framework for dynamic multi-human environments. HumanWay
explicitly maintains a human-centric semantic--motion representation and
uses it to connect high-level social reasoning with prediction-aware
navigation. The framework is organized around two complementary processes:
\textbf{Predictive Human-Centric Social Reasoning (PHSR)}, which determines
\emph{who matters and where the robot should navigate}, and
\textbf{Trajectory-Guided Human-Aware Planning (TG-HAP)}, which determines
\emph{how the robot should safely reach the selected target as humans move}.
The overall framework is shown in Fig.~\ref{fig:humanway_overview}.

PHSR integrates human activity semantics, spatial relations, and anticipated
motion into a human-centric social representation. Rather than treating human
activity as a descriptive label, PHSR transforms the resulting representation
into executable observation, approach, or passing waypoints. These
human-conditioned candidates augment the original navigation candidates and
allow the zero-shot high-level MLLM to directly reason about spatial actions
with respect to task-relevant people.

TG-HAP complements this semantic reasoning with predictive execution.
Internally, temporally consistent human trajectories are obtained by aligning
and fusing overlapping forecasts across consecutive observation windows,
reducing instability caused by ego-motion and rolling prediction.
The resulting future human states are then used to anticipate robot--human
conflicts along the navigation route and adapt local navigation intent while
preserving the high-level semantic objective. Together, PHSR and TG-HAP
connect human understanding, future-motion reasoning, and closed-loop
execution within a unified navigation process.

We evaluate HumanWay on the HA-VLNCE val\_unseen split.
Compared with prior zero-shot methods, HumanWay improves the success rate
by \textbf{20\%}, while reducing the collision rate and total collision rate
by \textbf{65\%} and \textbf{93\%}, respectively. These results demonstrate
that explicitly coupling human-centric social reasoning with trajectory-guided
planning can simultaneously improve task completion and human-interaction
safety.

The main contributions are:
\begin{itemize}
    \item We propose \textbf{HumanWay}, a zero-shot human-aware VLN framework
    that unifies human semantics, anticipated motion, and closed-loop
    navigation through a human-centric semantic--motion representation.

    \item We introduce \textbf{TG-HAP}, which couples temporally consistent
    human-motion prediction with prediction-aware local planning, allowing
    the robot to anticipate future robot--human conflicts while preserving
    the high-level semantic objective.

    \item We introduce \textbf{PHSR}, which integrates human activity
    semantics, spatial relations, and anticipated motion into a human-centric
    social representation and converts it into executable human-related
    waypoints for high-level MLLM reasoning.
\end{itemize}


\section{Related Work}

\subsection{Zero-Shot Vision-and-Language Navigation}

Large language and multimodal foundation models have advanced zero-shot
Vision-and-Language Navigation (VLN)~\cite{zhou2024navgpt,
zhou2024navgpt2,chen2024mapgpt,qiao2025opennav}. In existing zero-shot
VLN methods, navigation and high-level decision policies are not
task-specifically trained or fine-tuned on the target benchmark, while
auxiliary perception or candidate-generation modules, such as waypoint
predictors, may be trained separately. Representative approaches including
NavGPT~\cite{zhou2024navgpt}, MapGPT~\cite{chen2024mapgpt},
Open-Nav~\cite{qiao2025opennav}, and SmartWay~\cite{shi2025smartway}
use foundation models for instruction reasoning, mapping, and waypoint
selection. Recent work further explores instruction-level planning and
video/RGB-D reasoning~\cite{long2025instructnav,zhang2024navid,
cheng2025navila}. However, most methods mainly reason over static scene
semantics and navigable candidates, with limited modeling of dynamic humans
and their future influence on navigation.

\subsection{Human-Aware and Socially Aware Navigation}

Human-aware VLN extends static navigation to environments shared with moving
people~\cite{li2024havln,dong2026havln2}. HA-VLN~\cite{li2024havln}
introduces dynamic humans and human-related instructions, while recent methods
incorporate human pose, activity, and motion cues into navigation
reasoning~\cite{xu2026hcsg}. Socially aware navigation further studies safe
and socially compliant interaction in human-populated
environments~\cite{singamaneni2024survey,samavi2025sicnav,
samavi2025sicnavdiffusion,chen2026socialnav}. Nevertheless, human semantics
are often treated as auxiliary features or navigation constraints rather than
explicitly converted into task-conditioned spatial objectives. Our PHSR
instead organizes activity semantics, spatial relations, and anticipated
motion around task-relevant humans and transforms them into executable
human-conditioned waypoints.

\subsection{Human Trajectory Prediction and Predictive Navigation}

Human trajectory prediction provides future motion priors for navigation in
dynamic environments. Social-STGCNN~\cite{mohamed2020socialstgcnn} models
social interactions with spatio-temporal graphs, while
Trajectron++~\cite{salzmann2020trajectronpp} captures multimodal multi-agent
futures; recent diffusion-based methods further improve trajectory
forecasting~\cite{mao2023led,bae2024singulartrajectory}. Predicted human
motion has also been incorporated into socially aware navigation and dynamic
obstacle avoidance~\cite{samavi2025sicnav,samavi2025sicnavdiffusion}.
However, prediction and planning are often treated as separate stages,
making execution sensitive to inconsistent or outdated forecasts. Our TG-HAP
instead couples temporally consistent online forecasting with local planning,
continuously updating both future human states and navigation decisions.


\begin{figure}[t]
    \centering
    \includegraphics[width=\linewidth]{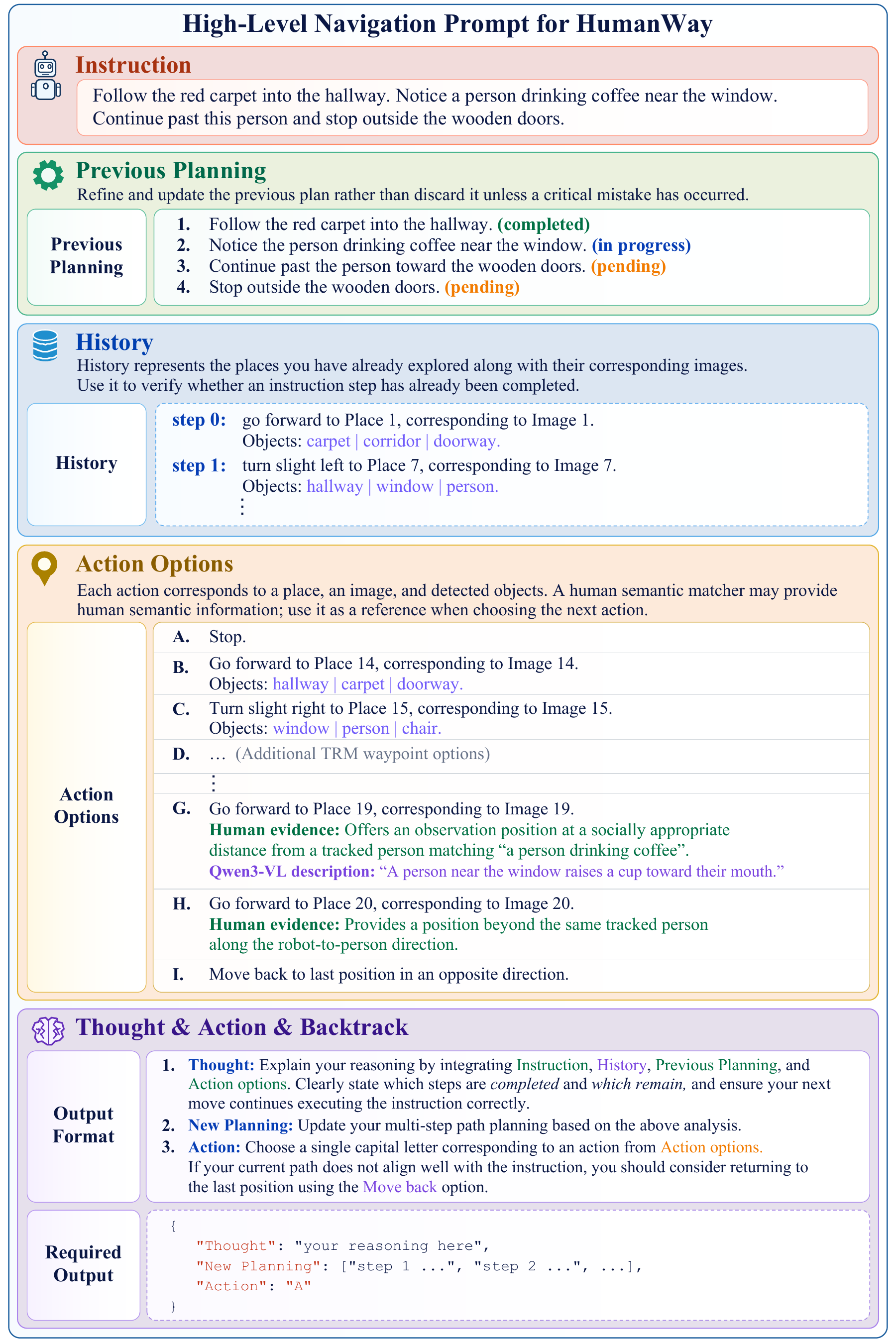}
    \caption{
    Example high-level navigation prompt in HumanWay.
    PHSR augments scene-based action candidates with human-conditioned
    waypoints and activity evidence. The zero-shot MLLM is prompted to use
    the instruction, previous plan, and navigation history to return
    \texttt{Thought}, \texttt{New Planning}, and \texttt{Action}.
    Backtracking remains an available action.
    }
    \label{fig:humanway_prompt}
    \vspace{-6mm} 
\end{figure}

\section{Method}
\label{sec:method}

\subsection{HumanWay: Human-Centric Closed-Loop Navigation}
\label{sec:overview}

We consider zero-shot Vision-and-Language Navigation (VLN) in unknown
continuous environments containing static obstacles and dynamic humans.
Given a natural-language instruction $I$ and sequential RGB-D observations,
the agent must identify a task-relevant navigation target and safely execute
the instruction as human states evolve.

The key idea of HumanWay is to explicitly model each tracked person as a
task-relevant dynamic entity whose activity semantics, relative geometry,
and anticipated motion jointly affect navigation. HumanWay consists of two
complementary components. Predictive Human-Centric Social Reasoning (PHSR)
determines \emph{who is relevant and where the robot should navigate},
whereas Trajectory-Guided Human-Aware Planning (TG-HAP) determines
\emph{how the selected target should be safely reached under future human
motion}. The temporally consistent forecasts maintained by TG-HAP are shared
with PHSR and the local planner, forming a unified human-centric
semantic--motion state.

The original waypoint generator~\cite{shi2025smartway} first produces
scene-based navigation candidates. When the instruction refers to a person
or human activity, PHSR conservatively augments this set with
human-conditioned waypoints. A frozen high-level MLLM operating in a
zero-shot manner selects the next semantic target from the combined candidate
set, which is subsequently executed by TG-HAP. Only the first low-level
action is applied before re-observation, human-state update, and replanning,
yielding a closed loop of perception, human reasoning, prediction, and
execution.

\subsection{Trajectory-Guided Human-Aware Planning}
\label{sec:tghap}

TG-HAP couples online human forecasting with local planning so that
anticipated human motion can influence robot behavior before an interaction
occurs.

\paragraph{Temporally Consistent Human Forecasting.}
Human positions recovered from RGB-D observations are transformed into a
shared world frame through ego-motion compensation. Multi-human motion
histories are encoded by a spatio-temporal interaction graph. We combine a
constant-velocity motion prior with a learned interaction residual:
\begin{equation}
\hat{\mathbf{P}}_t^j
=
\mathbf{P}_{t}^{j,\mathrm{prior}}
+
\mathbf{G}_t^j
\odot
\mathbf{R}_{\theta}
(\mathbf{H}_t,\mathcal{G}_t),
\label{eq:gated_residual}
\end{equation}
where $t$ indexes observation steps, $j$ indexes tracked humans,
$\mathbf{H}_t$ contains observed ground-plane trajectories, and
$\mathcal{G}_t$ encodes temporal evolution and inter-person motion
relations. $\mathbf{P}_{t}^{j,\mathrm{prior}}$ is the constant-velocity
forecast, $\mathbf{R}_{\theta}$ predicts the interaction residual, and
$\mathbf{G}_t^j$ gates its contribution. Here, $\odot$ denotes element-wise
multiplication, and positions $\mathbf{p}_t^j\in\mathbb{R}^2$ are expressed
on the shared world-frame ground plane.

Independent rolling forecasts may exhibit discontinuities across consecutive
observation windows. We therefore retain previous forecasts as trajectory
chunks, align them to the latest observation, and fuse predictions referring
to the same future time:
\begin{equation}
\begin{aligned}
\Delta_t^{j,s}
&=
\mathbf{p}_t^j-\hat{\mathbf{p}}_{t}^{j,s},\\
\mathbf{q}_{s,\ell}^{j}
&=
\hat{\mathbf{p}}_{t+\ell}^{j,s}+\Delta_t^{j,s},\\
\bar{\mathbf{p}}_{t+\ell}^{j}
&=
\frac{
\sum_{s\in\Omega_{t,\ell}}
\omega_{s,\ell}\mathbf{q}_{s,\ell}^{j}
}{
\sum_{s\in\Omega_{t,\ell}}\omega_{s,\ell}
}.
\end{aligned}
\label{eq:chunk_fusion}
\end{equation}
Here, $s$ denotes the issue time of a retained trajectory chunk,
$\ell$ the future-step offset, and $\Omega_{t,\ell}$ the set of chunks
covering the same absolute future time $t+\ell$. The alignment offset
$\Delta_t^{j,s}$ corrects each historical chunk using the latest observed
position. Fusion weights are defined as
\begin{equation}
\omega_{s,\ell}
=
\exp\!\left[
-\lambda_a(t-s)
-\lambda_h(t+\ell-s-1)
\right],
\label{eq:chunk_weight}
\end{equation}
where $\lambda_a,\lambda_h\geq0$ control age and prediction-horizon decay.
The resulting trajectory
$\bar{\mathbf{P}}_t^j=
\{\bar{\mathbf{p}}_{t+\ell}^j\}_{\ell=1}^{T_f}$,
where $T_f$ denotes the prediction horizon in discrete future steps,
suppresses cross-window discontinuities while preserving the underlying
motion trend.

\paragraph{Prediction-Aware Hierarchical Planning.}
Given an MLLM-selected waypoint, TG-HAP updates the online map and computes
a reference route $\mathcal{P}_t$. The nominal robot motion is rolled out
over a finite horizon and compared with the temporally aligned human
forecasts. For robot transition
$\mathbf{r}_k\!\rightarrow\!\mathbf{r}_{k+1}$ and person $j$, the
continuous relative clearance is
\begin{equation}
\begin{aligned}
\mathbf{a}_k^j
&=
\mathbf{r}_k-\bar{\mathbf{p}}_{t+k}^{j},\\
\mathbf{b}_k^j
&=
(\mathbf{r}_{k+1}-\mathbf{r}_k)
-
(\bar{\mathbf{p}}_{t+k+1}^{j}
-\bar{\mathbf{p}}_{t+k}^{j}),\\
d_k^j
&=
\min_{\alpha\in[0,1]}
\left\|
\mathbf{a}_k^j+\alpha\mathbf{b}_k^j
\right\|_2 .
\end{aligned}
\label{eq:tghap_clearance}
\end{equation}
Here, $k$ indexes local control intervals and $\mathbf{r}_k$ denotes the
nominal robot position. Robot and human forecasts share the same time grid,
with $\bar{\mathbf{p}}_t^j=\mathbf{p}_t^j$. The interpolation parameter
$\alpha$ evaluates both motions at the same instant within an interval,
allowing trajectory crossings to be detected beyond endpoint-only checks.

A horizon-dependent safety margin
\begin{equation}
R_k = R_s+\eta(k+1)
\label{eq:safety_margin}
\end{equation}
triggers predictive intervention when
\begin{equation}
\min_{j,k}(d_k^j-R_k)\leq0,
\label{eq:conflict_condition}
\end{equation}
where $R_s$ is the base exclusion radius and $\eta\geq0$ controls
horizon-dependent safety inflation.

If no conflict is predicted, the nominal route is preserved. Otherwise,
TG-HAP constructs a bounded time-expanded graph around $\mathcal{P}_t$,
whose nodes represent route points, nearby traversable offsets, and waiting
states. The local path $\pi$ minimizes
\begin{equation}
J(\pi)
=
\sum_k
\left[
c_{\mathrm{move/wait}}(e_k)
+
\lambda_c\phi(d_k,R_k,R_k^c)
\right],
\label{eq:tghap_objective}
\end{equation}
where $e_k=(\mathbf{r}_k,\mathbf{r}_{k+1})$,
$d_k=\min_j d_k^j$, and $c_{\mathrm{move/wait}}$ denotes the movement
or waiting cost. The coefficient $\lambda_c\geq0$ weights the proximity
penalty, and
$R_k^c=R_c+\eta(k+1)$, with $R_c>R_s$, defines a horizon-dependent
caution radius:
\begin{equation}
\phi(d,R,R^c)
=
\left[
\operatorname{clip}
\left(
\frac{R^c-d}{R^c-R},0,1
\right)
\right]^2.
\label{eq:proximity_cost}
\end{equation}
Here, $\operatorname{clip}(z,0,1)$ bounds $z$ to $[0,1]$, and transitions
violating the safety margin are rejected.

Only the first transition of the optimized local plan is executed before
human forecasts and planning are updated. TG-HAP therefore forms a
receding-horizon prediction--planning loop that anticipates dynamic
robot--human interactions while preserving the high-level semantic target.

\subsection{Predictive Human-Centric Social Reasoning}
\label{sec:phsr}

PHSR converts human understanding into executable spatial decisions by
explicitly coupling activity semantics, robot--human geometry, and
anticipated motion.

\paragraph{Human-Centric Social Representation.}
For each tracked person $j$, the robot maintains a short RGB observation
clip $\mathcal{V}_j$, a world-frame position $\mathbf{p}_t^j$, and the
predicted trajectory $\bar{\mathbf{P}}_t^j$. Given instruction $I$, a
vision--language model performs instruction-conditioned human association:
\begin{equation}
\begin{aligned}
j^\star
&=
\mathcal{F}_{\mathrm{VLM}}
\left(
I,\{\mathcal{V}_j\}_{j\in\mathcal{H}_t}
\right),\\
j^\star
&\in
\mathcal{H}_t
\cup
\{\mathrm{NONE},\mathrm{UNCERTAIN}\}.
\end{aligned}
\label{eq:human_selection}
\end{equation}
Here, $\mathcal{H}_t$ denotes the set of eligible human track IDs, and
$\mathcal{V}_j$ contains eight temporally ordered RGB observations from
track $j$. \texttt{NONE} denotes that no candidate matches the instruction,
whereas \texttt{UNCERTAIN} indicates insufficient evidence. These rejection
states avoid forcing an unreliable human association. The model additionally
produces a concise activity description $s_j$.

Each tracked person is represented as
\begin{equation}
\mathcal{R}_t^j
=
\left(
s_j,\;
\mathbf{p}_t^j-\mathbf{x}_t,\;
\bar{\mathbf{P}}_t^j
\right),
\label{eq:human_representation}
\end{equation}
where $\mathbf{x}_t\in\mathbb{R}^2$ is the robot ground-plane position
in the same world frame. This representation explicitly couples
\emph{what the person is doing}, \emph{where the person is relative to the
robot}, and \emph{how this relation may evolve}.

\begin{figure}[t]
    \centering
    \includegraphics[width=\linewidth]{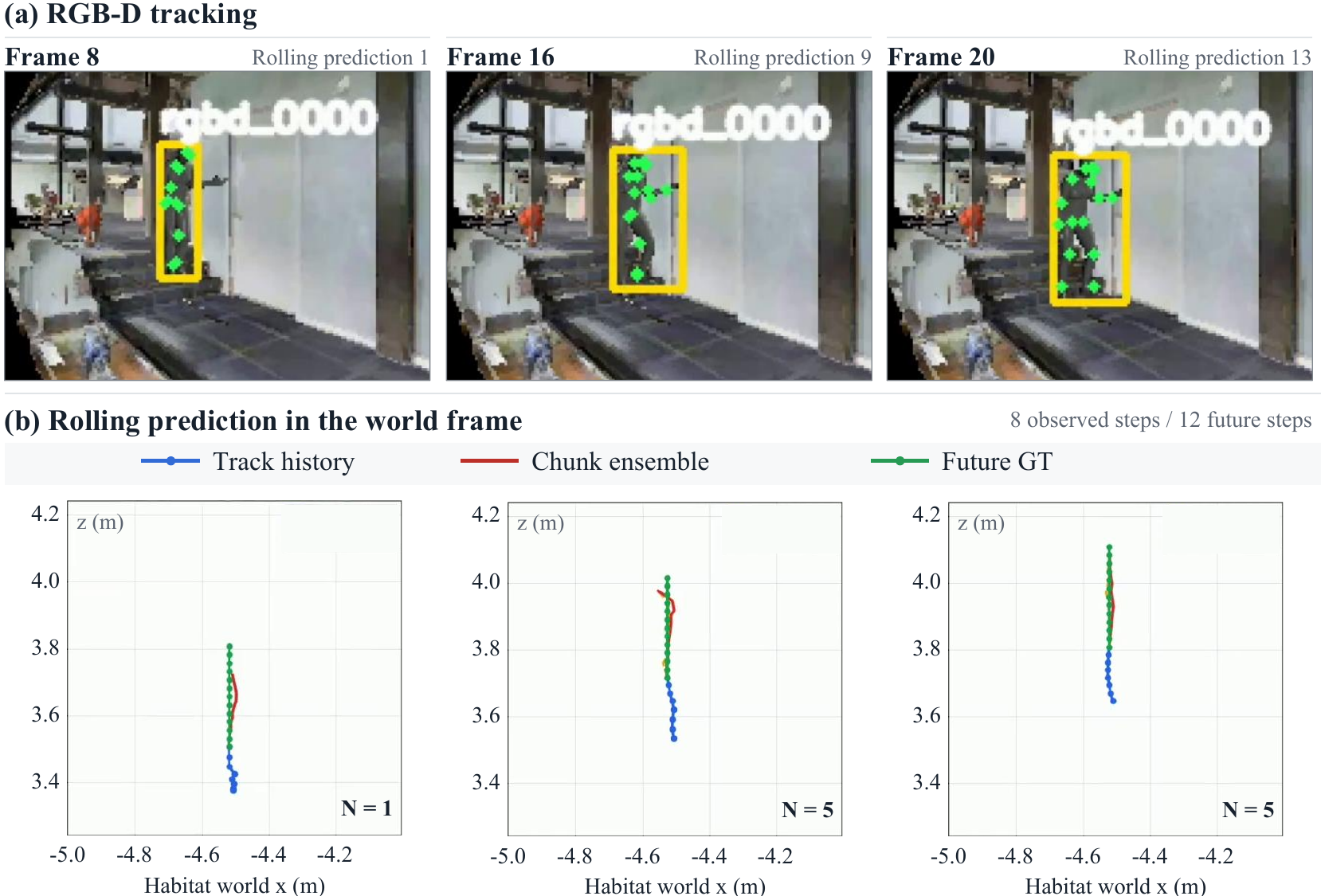}
    \caption{
    Rolling human-motion forecasting in TG-HAP.
    (a) RGB-D human tracking at Frames 8, 16, and 20.
    (b) Corresponding track histories, fused forecasts (chunk ensemble),
    and future ground-truth trajectories in the Habitat world frame.
    $N$ denotes the number of trajectory chunks used for fusion.
    }
    \label{fig:tcdhtp_qualitative}
    \vspace{-2mm}
\end{figure}

\begin{figure}[t]
    \centering
    \includegraphics[width=\linewidth]{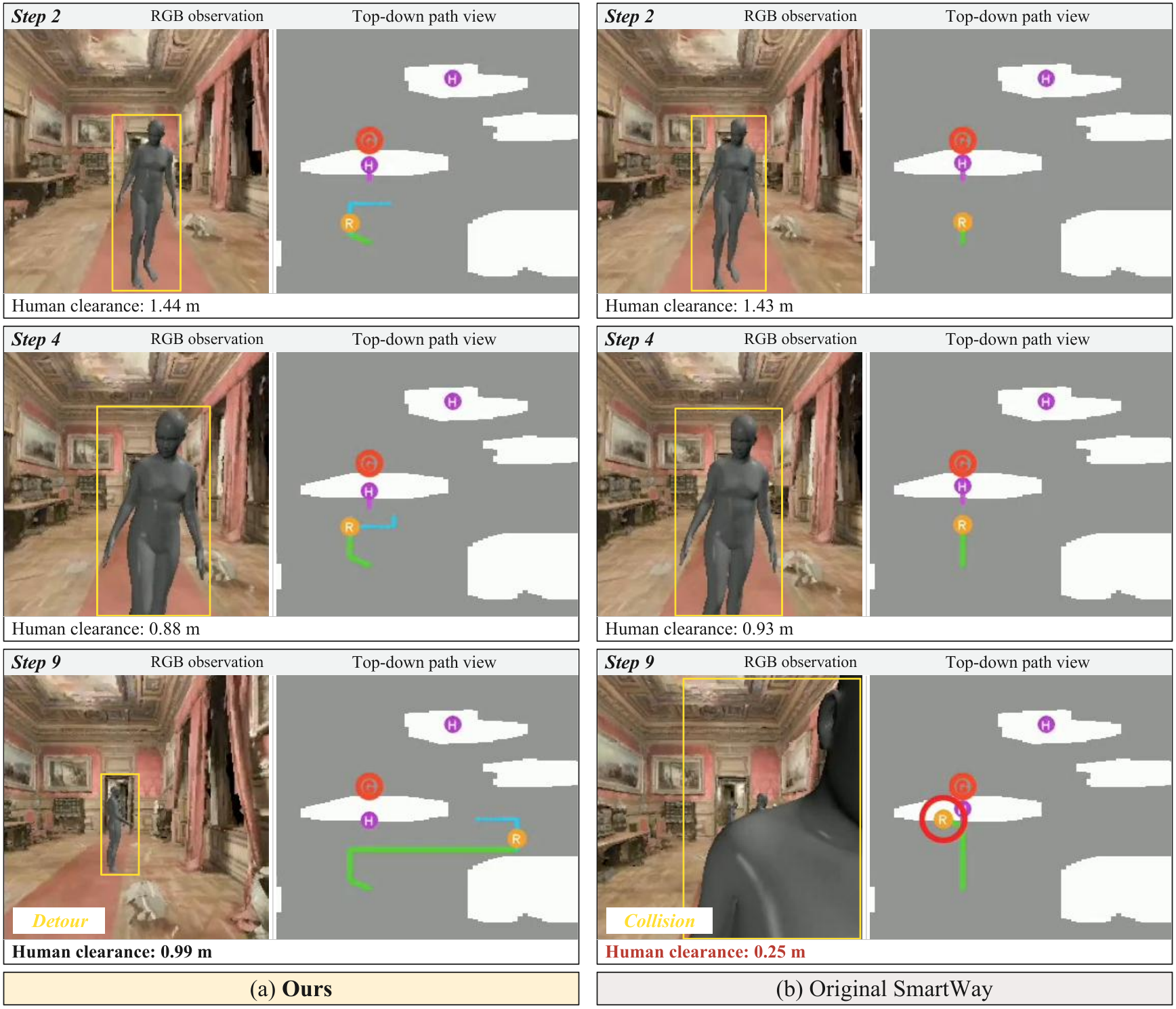}
    \caption{
    Qualitative comparison of (a) HumanWay and (b) SmartWay
    at navigation Steps 2, 4, and 9.
    Each stage shows the RGB observation, top-down path view,
    and robot--human clearance. HumanWay takes a local detour,
    whereas SmartWay collides with the pedestrian in the illustrated
    interaction.
    }
    \label{fig:qualitative_navigation}
    \vspace{-6mm}
\end{figure}

\begin{figure}[t]
    \centering
    \includegraphics[width=\linewidth]{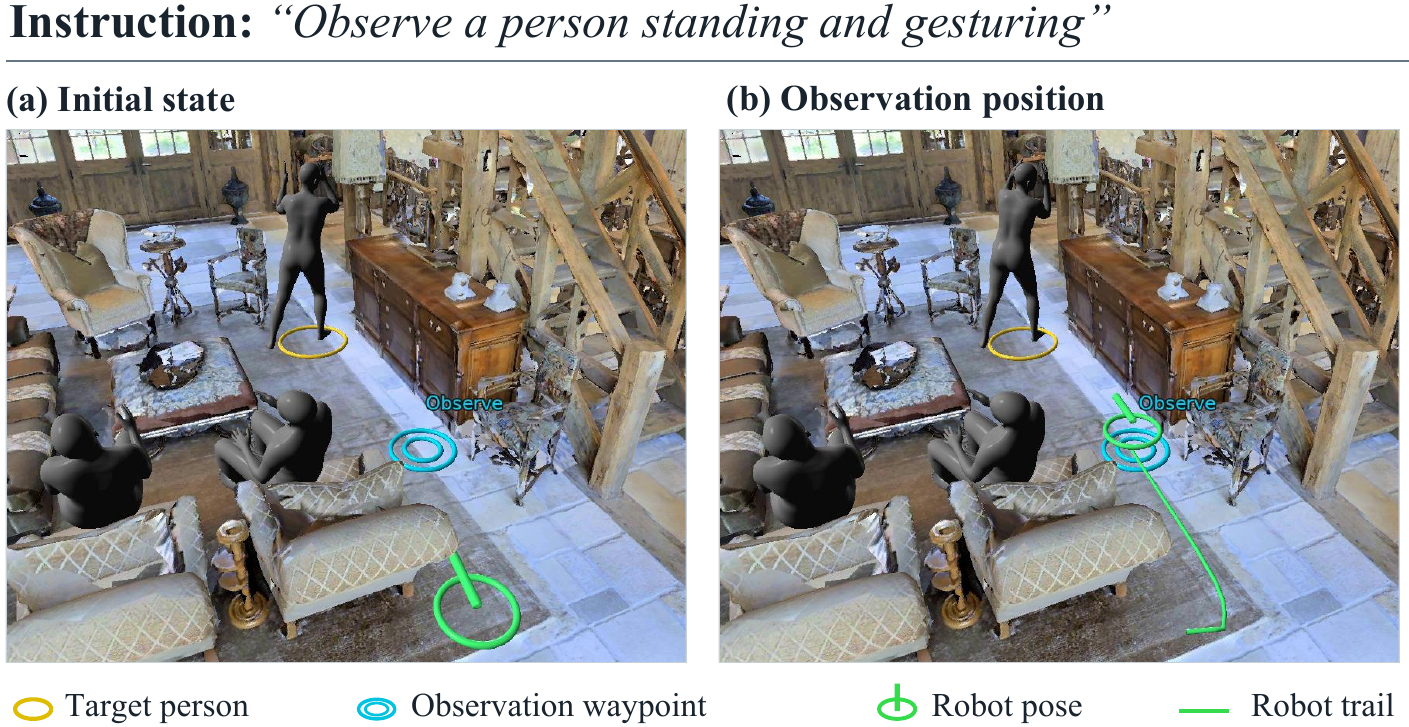}
    \caption{
    Simulation keyframes for the instruction
    ``Observe a person standing and gesturing.''
    The robot approaches the observation waypoint near the target person.
    }
\label{fig:observe_gesturing}
    \label{fig:qualitative_navigation}
    \vspace{-6mm}
\end{figure}

\paragraph{Executable Human-Related Waypoint Reasoning.}
A waypoint defined from the current human position may become invalid before
the robot reaches it. PHSR therefore reasons about the predicted human state
at the robot's estimated arrival time. For a candidate waypoint
$\mathbf{w}_i$ with robot-to-candidate path length $L_i$,
\begin{equation}
\begin{aligned}
\tau_i &= \frac{L_i}{v_r}, \qquad
\tau_i^q=\min\{\tau_i,T_f\Delta t\},\\
\mathbf{p}_{j,i}^{\mathrm{arr}}
&=
\bar{\mathbf{p}}_j(t+\tau_i^q),
\end{aligned}
\label{eq:arrival_state}
\end{equation}
where $v_r>0$ is the nominal robot speed and $\Delta t$ is the prediction
sampling interval. Fractional query times are obtained by linear
interpolation, while queries beyond the prediction horizon $T_f\Delta t$
use the final predicted state.

Using the unit direction
\begin{equation}
\mathbf{u}_{j,i}
=
\frac{
\mathbf{p}_{j,i}^{\mathrm{arr}}-\mathbf{x}_t
}{
\|\mathbf{p}_{j,i}^{\mathrm{arr}}-\mathbf{x}_t\|_2
},
\end{equation}
PHSR defines complementary human-relative spatial anchors:
\begin{equation}
\begin{aligned}
\mathbf{a}_{i}^{\mathrm{obs}}
&=
\mathbf{p}_{j,i}^{\mathrm{arr}}
-d_{\mathrm{obs}}\mathbf{u}_{j,i},\\
\mathbf{a}_{i}^{\mathrm{pass}}
&=
\mathbf{p}_{j,i}^{\mathrm{arr}}
+d_{\mathrm{pass}}\mathbf{u}_{j,i}.
\end{aligned}
\label{eq:human_spatial_anchors}
\end{equation}
Here, $d_{\mathrm{obs}},d_{\mathrm{pass}}>0$ denote the near-side
observation and far-side passing offsets along the robot--human direction,
rather than the person's anatomical facing direction. These anchors provide
executable alternatives for observing/approaching or passing the
task-relevant person.

Candidate waypoints are validated using free-space support, reachability,
human clearance, and route consistency. Feasible human-conditioned
candidates conservatively augment, rather than replace, the original
scene-based candidates:
\begin{equation}
\mathcal{W}_t
=
\mathcal{W}_{\mathrm{base}}
\cup
\mathcal{W}_{\mathrm{human}},
\qquad
|\mathcal{W}_{\mathrm{human}}|\leq2.
\label{eq:conservative_augmentation}
\end{equation}
Here, $\mathcal{W}_{\mathrm{base}}$ contains the original scene-based
waypoints and $\mathcal{W}_{\mathrm{human}}$ contains validated
human-conditioned candidates. The set union preserves all original
candidates while removing duplicates. If no reliable person match or
feasible human-related waypoint exists,
$\mathcal{W}_{\mathrm{human}}=\varnothing$.

The frozen high-level MLLM selects among scene-based and human-conditioned
candidates using the instruction, navigation history, observations, and
human evidence. The selected waypoint is then passed to TG-HAP for
prediction-aware execution. Thus, PHSR converts human-centric
semantic--motion information into task-conditioned spatial objectives,
while TG-HAP makes those objectives executable under evolving human motion.


\begin{table*}[t]
    \centering
    \caption{
Comparison with existing methods on HA-VLNCE \texttt{val\_unseen}.
Higher SR and lower CR and TCR indicate better performance.
}
    \label{tab:sota}

    \small
    \setlength{\tabcolsep}{6pt}
    \renewcommand{\arraystretch}{1.12}

    \begin{tabular*}{\textwidth}{@{\extracolsep{\fill}}llccc@{}}
        \toprule
        Paradigm
        & Method
        & TCR $\downarrow$
        & CR $\downarrow$
        & SR $\uparrow$ \\
        \midrule

        Retrained
        & HA-VLN-CMA~\cite{li2024havln}
        & 47.06 & 0.77 & 0.07 \\

        & HA-VLN-CMA-DA~\cite{li2024havln}
        & 27.25 & 0.69 & 0.09 \\

        & HA-VLN-VL~\cite{li2024havln}
        & 6.63 & 0.59 & 0.14 \\

        & LAW-VLNCE~\cite{raychaudhuri2021law}
        & 5.88 & 0.65 & 0.15 \\

        & DUET~\cite{chen2022duet}
        & 5.74 & 0.63 & 0.16 \\

        & ETPNav~\cite{an2025etpnav}
        & 6.94 & 0.58 & 0.17 \\

        & GridMM~\cite{wang2023gridmm}
        & 5.76 & 0.59 & 0.18 \\

        & BEVBert~\cite{an2023bevbert}
        & \textbf{4.71} & 0.55 & 0.21 \\

        & HCSG~\cite{xu2026hcsg}
        & 5.02 & \textbf{0.36} & \textbf{0.24} \\

        \midrule

        Zero-Shot
        & HA-VLN-CMA~\cite{li2024havln}
        & 63.96 & 0.76 & 0.03 \\

        & HA-VLN-CMA-DA~\cite{li2024havln}
        & 38.22 & 0.73 & 0.05 \\

        & HA-VLN-VL~\cite{li2024havln}
        & 3.97 & 0.46 & 0.06 \\

        & ETPNav~\cite{an2025etpnav}
        & 7.94 & 0.71 & 0.08 \\

        & BEVBert~\cite{an2023bevbert}
        & 5.72 & 0.56 & 0.15 \\

        & Navid~\cite{zhang2024navid}
        & 10.59 & 0.67 & 0.07 \\

        & Navila~\cite{cheng2025navila}
        & 7.28 & 0.61 & 0.10 \\

        & SmartWay~\cite{shi2025smartway}
        & 31.38 & 0.60 & 0.08 \\
        
        & \textbf{HumanWay (Ours)}
        & \textbf{0.28}
        & \textbf{0.16}
        & \textbf{0.18} \\

        \bottomrule
    \end{tabular*}

    \vspace{-6pt}
\end{table*}

\begin{table}[t]
    \centering
    \caption{
Module-level ablation of HumanWay on a random 100-episode subset.
}
    \label{tab:system_ablation}

    \footnotesize
    \setlength{\tabcolsep}{3pt}
    \renewcommand{\arraystretch}{1.15}

    \resizebox{\columnwidth}{!}{%
    \begin{tabular}{@{}lcccccc@{}}
        \toprule
        & \multicolumn{3}{c}{Components}
        & \multicolumn{3}{c}{Performance} \\
        \cmidrule(lr){2-4}
        \cmidrule(l){5-7}

        Configuration
        & Forecasting
        & TG-HAP
        & PHSR
        & TCR $\downarrow$
        & CR $\downarrow$
        & SR $\uparrow$ \\
        \midrule

        SmartWay~\cite{shi2025smartway}
        & -- & -- & --
        & 42.47
        & 0.58
        & 0.08 \\

        + Forecasting
        & $\checkmark$
        & --
        & --
        & 42.47
        & 0.58
        & 0.08 \\

        + TG-HAP
        & $\checkmark$
        & $\checkmark$
        & --
        & 0.86
        & 0.26
        & 0.15 \\

        \textbf{HumanWay}
        & $\checkmark$
        & $\checkmark$
        & $\checkmark$
        & \textbf{0.23}
        & \textbf{0.14}
        & \textbf{0.18} \\

        \bottomrule
    \end{tabular}%
    }

    \vspace{-6pt}
\end{table}

\begin{table}[t]
    \centering
    \caption{
Accuracy and temporal consistency of the forecasting component in TG-HAP
on identical rolling RGB-D tracks.
}
    \label{tab:chunk_baselines}

    \footnotesize
    \setlength{\tabcolsep}{2.5pt}
    \renewcommand{\arraystretch}{1.15}

    \resizebox{\columnwidth}{!}{%
    \begin{tabular}{@{}lccccccc@{}}
        \toprule
        Method
        & $K$
        & Decay
        & Reset
        & ADE $\downarrow$
        & FDE $\downarrow$
        & Jitter $\downarrow$
        & Reduction $\uparrow$ \\
        \midrule

        Robust CV
        & -- & -- & --
        & 0.02847
        & 0.05280
        & 0.01874
        & -16.17\% \\

        \shortstack[l]{Kalman CV\\(8-frame)}
        & -- & -- & --
        & 0.02299
        & 0.04265
        & 0.01521
        & 5.72\% \\

        Social-STGCNN~\cite{mohamed2020socialstgcnn}
        & -- & -- & --
        & 0.05448
        & 0.07373
        & 0.03227
        & -100.06\% \\

        \midrule

        \shortstack[l]{Single-window\\residual predictor}
        & 1 & -- & --
        & 0.01868
        & \textbf{0.03853}
        & 0.01613
        & 0.00\% \\

        \shortstack[l]{Ours}
        & 3 & 0.05 & 0.20
        & \textbf{0.01854}
        & \textbf{0.03853}
        & 0.01243
        & 22.95\% \\

        \shortstack[l]{\textbf{Ours}}
        & 5 & 0.05 & 0.20
        & 0.01878
        & \textbf{0.03853}
        & 0.01137
        & 29.51\% \\

        \shortstack[l]{Ours}
        & 7 & 0.05 & 0.30
        & 0.01894
        & \textbf{0.03853}
        & \textbf{0.01089}
        & \textbf{32.50\%} \\

        \bottomrule
    \end{tabular}%
    }

    \vspace{-6pt}
\end{table}

\begin{table}[t]
    \centering
    \caption{Prediction-aware local planning performance in narrow-passage scenarios under Habitat RGB-D observations.}
    \label{tab:planner_comparison}

    \footnotesize
    \setlength{\tabcolsep}{3.2pt}
    \renewcommand{\arraystretch}{1.12}

    \begin{tabular}{@{}lcccc@{}}
        \toprule
        & \multicolumn{2}{c}{Task Completion}
        & \multicolumn{2}{c}{Human Safety} \\
        \cmidrule(lr){2-3}
        \cmidrule(l){4-5}

        Method
        & \shortstack{Arrival\\Rate $\uparrow$}
        & \shortstack{Safe Arrival\\Rate $\uparrow$}
        & \shortstack{Collision\\Rate $\downarrow$}
        & \shortstack{Intrusion\\Rate $\downarrow$} \\
        \midrule

        Reactive Execution
        & \textbf{80.7}
        & 28.0
        & 71.3
        & 4.0 \\

        Global Planning Only
        & \underline{68.7}
        & \underline{56.7}
        & \underline{26.0}
        & \underline{0.7} \\

        DWA-Based Local Planning
        & 48.0
        & 46.0
        & 26.7
        & \underline{0.7} \\

        \midrule

        \textbf{TG-HAP (Ours)}
        & \underline{68.7}
        & \textbf{64.7}
        & \textbf{21.3}
        & \textbf{0.0} \\

        \bottomrule
    \end{tabular}
\end{table}

\begin{table}[t]
    \centering
    \caption{
    Target-human association accuracy on 125 queries
    using scene-metadata-derived reference labels.
    }
    \label{tab:positive_human_association}

    \footnotesize
    \setlength{\tabcolsep}{22pt}
    \renewcommand{\arraystretch}{1.12}

    \begin{tabular}{@{}lcc@{}}
        \toprule
        Method & Frames & Accuracy (\%) $\uparrow$ \\
        \midrule
        CLIP                    & 8 (mean) & 1.6 \\
        GPT-4o                  & 8        & 33.6 \\
        Qwen3-VL-2B-Instruct    & 1        & \underline{60.0} \\
        Qwen3-VL-2B-Instruct    & 8        & \textbf{64.8} \\
        \bottomrule
    \end{tabular}

    \vspace{-4mm}
\end{table}

\section{Experiments}
\label{sec:experiments}

We evaluate HumanWay from six complementary perspectives:
overall zero-shot navigation, module-level contributions, temporal
consistency of human forecasting, prediction-aware local planning,
human-association accuracy, and real-world transfer. We additionally
provide qualitative examples to illustrate the resulting navigation behavior.

\subsection{Experimental Setup}
\label{sec:exp_setup}

\paragraph{Benchmark and Protocol.}
Following the HA-VLN evaluation protocol and zero-shot VLN-CE~\cite{shi2025smartway} methods, we evaluate HumanWay on HA-VLNCE \texttt{val\_unseen}, a continuous
human-aware VLN benchmark with dynamic humans and human-related instructions
grounded in activities and spatial relations. The \texttt{val\_unseen} split
evaluates generalization to unseen environments under dynamic multi-human
interactions.

\paragraph{Metrics.}
For end-to-end navigation, we report Success Rate (SR), Collision Rate (CR),
and Total Collision Rate (TCR), following HA-VLNCE/VLN-CE
protocols~\cite{dong2026havln2,krantz2020vlnce}.
Human forecasting is evaluated using ADE, FDE, and rolling Jitter.
Local planning additionally reports arrival, safe-arrival, collision,
and human-space intrusion rates.

\paragraph{Implementation.}
HumanWay processes 12-view panoramic RGB-D observations.
YOLO-Pose detections are converted into world-frame human
tracks through depth back-projection and online tracking.
The trajectory predictor uses eight observations to forecast
twelve future steps, fusing up to five prediction chunks
for temporal consistency. It is trained on the HA-VLN
training split using RGB-D tracking samples and noise-augmented
ground-truth histories at a 3:2 sampling ratio, with
anchor-aligned future trajectories as supervision.
Training combines Huber prediction and residual losses,
gate supervision, temporal regularization, and a penalty
for errors exceeding the constant-velocity prior.

\begin{figure*}[t]
    \centering
    \includegraphics[width=\linewidth]{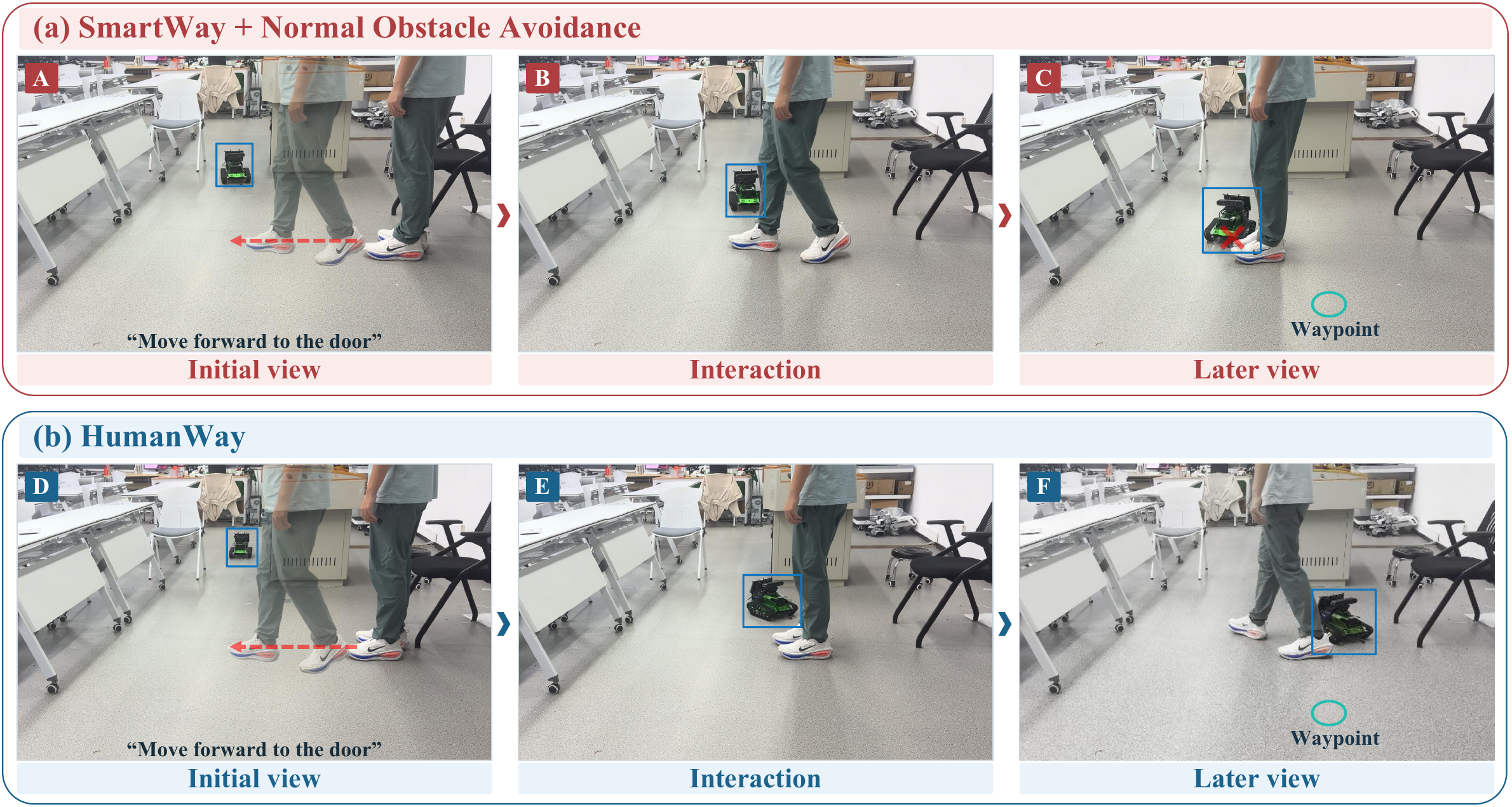}
    \caption{
    Real-world qualitative comparison of (a) SmartWay with basic obstacle
    avoidance and (b) HumanWay under the instruction
    ``Move forward to the door.''
    Keyframes show the initial configuration, pedestrian interaction,
    and subsequent motion. HumanWay adapts its local path around the
    pedestrian while preserving the navigation objective.
    Blue boxes highlight the robot, red dashed arrows indicate pedestrian
    motion, and cyan circles mark the navigation waypoint.
    The red cross marks the collision indicated in the baseline sequence.
    }
    \label{fig:realworld_comparison}
    \vspace{-6mm}
\end{figure*}

The original waypoint generator~\cite{shi2025smartway}
provides scene-based candidates. Frozen Qwen3-VL-2B-Instruct
performs activity-conditioned human association, and PHSR
augments candidates with human-related waypoints and semantic
evidence. Frozen GPT-4o selects the high-level waypoint,
which TG-HAP executes through online RGB-D global planning
and prediction-guided local control. Zero-shot refers to
MLLM-based navigation and semantic inference; the auxiliary
motion predictor is trained with supervision.

\subsection{Overall Zero-Shot Navigation}
\label{sec:sota}

Table~\ref{tab:sota} compares HumanWay with existing end-to-end and
zero-shot VLN methods. HumanWay achieves \textbf{0.18 SR},
\textbf{0.16 CR}, and \textbf{0.28 TCR}. Relative to the best previously
reported zero-shot result for each metric, it improves SR by \textbf{20\%}
while reducing CR and TCR by approximately \textbf{65\%} and
\textbf{93\%}, respectively. The simultaneous improvement in success and
collision metrics indicates that HumanWay improves safety without relying
on overly conservative navigation.

\subsection{Module-Level Ablation}
\label{sec:ablation}

Table~\ref{tab:system_ablation} evaluates the contributions of TG-HAP and
PHSR on a 100-episode subset. Forecasting alone does not affect navigation
performance. Incorporating prediction into TG-HAP improves SR from
0.08 to 0.15, while reducing CR from 0.58 to 0.26 and TCR from
42.47 to 0.86. Adding PHSR further increases SR to \textbf{0.18} and
reduces CR and TCR to \textbf{0.14} and \textbf{0.23}.
These results highlight the complementary roles of prediction-aware
execution and human-conditioned spatial reasoning.

\subsection{Temporal Consistency in TG-HAP}
\label{sec:trajectory_analysis}

We evaluate TG-HAP forecasting on 4,698 trajectories reconstructed from
online human tracking. As shown in Table~\ref{tab:chunk_baselines},
cross-window fusion with $K=5$ reduces rolling Jitter from
$0.01613$\,m to $0.01137$\,m (\textbf{29.5\%}) while maintaining
comparable ADE and FDE. $K=3$ yields the lowest ADE and $K=7$ the
lowest Jitter; we use $K=5$ as the default accuracy--consistency trade-off.

\subsection{Prediction-Aware Local Planning}
\label{sec:planner_analysis}

Table~\ref{tab:planner_comparison} evaluates the planning stage of TG-HAP
in narrow-passage scenarios. TG-HAP achieves a \textbf{21.3\%} collision
rate and zero measured human-space intrusion, while maintaining
68.7\% arrival and 64.7\% safe-arrival rates. Compared with global
planning alone, it improves safe arrival from 56.7\% to 64.7\% and
reduces collisions from 26.0\% to 21.3\%.

Fig. 5 shows a representative interaction:
HumanWay anticipates the pedestrian conflict and performs a local detour,
whereas SmartWay follows the nominal route and collides. The minimum
robot--human clearance increases from $0.254$\,m to $0.813$\,m.

\subsection{Human Association Analysis}
\label{sec:human_association}

Table~\ref{tab:positive_human_association} evaluates target-human
association on 125 queries. Qwen3-VL-2B-Instruct achieves
\textbf{64.8\%} accuracy with eight-frame inputs, compared with
60.0\% for its single-frame variant, 33.6\% for GPT-4o, and 1.6\%
for frame-averaged CLIP. The 4.8-point gain over single-frame input
supports the use of short-term temporal context in PHSR.
Fig.~\ref{fig:observe_gesturing} illustrates a representative execution in
which an instruction-relevant person is associated with an observation
waypoint.

\subsection{Real-World Validation}
\label{sec:realworld}

We further compare HumanWay with SmartWay equipped with basic obstacle
avoidance on a real mobile robot. Each method is tested in five repeated
trials under comparable conditions while a pedestrian crosses the robot's
route. HumanWay succeeds in 3/5 trials with 1/5 collisions, compared with
1/5 successes and 4/5 collisions for SmartWay.
Fig.~\ref{fig:realworld_comparison} shows representative executions:
HumanWay adapts its local path to avoid the pedestrian while preserving
the navigation goal. These results provide additional evidence for
prediction-aware local adaptation under real sensing and physical robot
motion.

\section{Conclusion}

We presented HumanWay, a zero-shot human-aware Vision-and-Language
Navigation framework for dynamic multi-human environments. HumanWay
explicitly constructs a human-centric semantic--motion representation
that integrates activity semantics, relative spatial relations, and
anticipated motion. PHSR associates language instructions with
task-relevant humans and converts their semantic--motion states into
executable human-related waypoints. TG-HAP explicitly incorporates
future human trajectories into local planning, using temporally consistent
forecasts to anticipate robot--human conflicts while preserving the
high-level navigation objective. Experiments on HA-VLNCE demonstrate higher
navigation success and substantially lower collision-related metrics, while
qualitative real-world tests further show the feasibility of prediction-aware
local adaptation on a physical robot. Future work will consider longer-horizon
tasks and more complex multi-human interactions.

\bibliographystyle{IEEEtran}
\bibliography{references}

@inproceedings{krantz2020vlnce,
  title     = {Beyond the Nav-Graph: Vision-and-Language Navigation in Continuous Environments},
  author    = {Krantz, Jacob and Wijmans, Erik and Majumdar, Arjun and Batra, Dhruv and Lee, Stefan},
  booktitle = {Proceedings of the European Conference on Computer Vision (ECCV)},
  pages     = {104--120},
  year      = {2020},
  doi       = {10.1007/978-3-030-58604-1_7}
}

@inproceedings{chen2022duet,
  title     = {Think Global, Act Local: Dual-Scale Graph Transformer for Vision-and-Language Navigation},
  author    = {Chen, Shizhe and Guhur, Pierre-Louis and Tapaswi, Makarand and Schmid, Cordelia and Laptev, Ivan},
  booktitle = {Proceedings of the IEEE/CVF Conference on Computer Vision and Pattern Recognition (CVPR)},
  pages     = {16537--16547},
  year      = {2022}
}

@inproceedings{an2023bevbert,
  title     = {{BEVBert}: Multimodal Map Pre-training for Language-Guided Navigation},
  author    = {An, Dong and Qi, Yuankai and Li, Yangguang and Huang, Yan and Wang, Liang and Tan, Tieniu and Shao, Jing},
  booktitle = {Proceedings of the IEEE/CVF International Conference on Computer Vision (ICCV)},
  pages     = {2737--2748},
  year      = {2023}
}

@inproceedings{wang2023gridmm,
  title     = {{GridMM}: Grid Memory Map for Vision-and-Language Navigation},
  author    = {Wang, Zihan and Li, Xiangyang and Yang, Jiahao and Liu, Yeqi and Jiang, Shuqiang},
  booktitle = {Proceedings of the IEEE/CVF International Conference on Computer Vision (ICCV)},
  pages     = {15625--15636},
  year      = {2023}
}

@article{an2025etpnav,
  title   = {{ETPNav}: Evolving Topological Planning for Vision-Language Navigation in Continuous Environments},
  author  = {An, Dong and Wang, Hanqing and Wang, Wenguan and Wang, Zun and Huang, Yan and He, Keji and Wang, Liang},
  journal = {IEEE Transactions on Pattern Analysis and Machine Intelligence},
  volume  = {47},
  number  = {7},
  pages   = {5130--5145},
  year    = {2025},
  doi     = {10.1109/TPAMI.2024.3386695}
}

@inproceedings{raychaudhuri2021law,
  title     = {Language-Aligned Waypoint ({LAW}) Supervision for Vision-and-Language Navigation in Continuous Environments},
  author    = {Raychaudhuri, Sonia and Wani, Saim and Patel, Shivansh and Jain, Unnat and Chang, Angel},
  booktitle = {Proceedings of the 2021 Conference on Empirical Methods in Natural Language Processing (EMNLP)},
  pages     = {4018--4028},
  year      = {2021},
  doi       = {10.18653/v1/2021.emnlp-main.328}
}

@inproceedings{zhou2024navgpt,
  title     = {{NavGPT}: Explicit Reasoning in Vision-and-Language Navigation with Large Language Models},
  author    = {Zhou, Gengze and Hong, Yicong and Wu, Qi},
  booktitle = {Proceedings of the AAAI Conference on Artificial Intelligence},
  volume    = {38},
  number    = {7},
  pages     = {7641--7649},
  year      = {2024},
  doi       = {10.1609/aaai.v38i7.28597}
}

@inproceedings{zhou2024navgpt2,
  title     = {{NavGPT-2}: Unleashing Navigational Reasoning Capability for Large Vision-Language Models},
  author    = {Zhou, Gengze and Hong, Yicong and Wang, Zun and Wang, Xin Eric and Wu, Qi},
  booktitle = {Proceedings of the European Conference on Computer Vision (ECCV)},
  pages     = {260--278},
  year      = {2024},
  doi       = {10.1007/978-3-031-72667-5_15}
}

@inproceedings{chen2024mapgpt,
  title     = {{MapGPT}: Map-Guided Prompting with Adaptive Path Planning for Vision-and-Language Navigation},
  author    = {Chen, Jiaqi and Lin, Bingqian and Xu, Ran and Chai, Zhenhua and Liang, Xiaodan and Wong, Kwan-Yee},
  booktitle = {Proceedings of the 62nd Annual Meeting of the Association for Computational Linguistics (ACL)},
  pages     = {9796--9810},
  year      = {2024},
  doi       = {10.18653/v1/2024.acl-long.529}
}

@inproceedings{long2025instructnav,
  title     = {{InstructNav}: Zero-Shot System for Generic Instruction Navigation in Unexplored Environment},
  author    = {Long, Yuxing and Cai, Wenzhe and Wang, Hongcheng and Zhan, Guanqi and Dong, Hao},
  booktitle = {Proceedings of The 8th Conference on Robot Learning},
  series    = {Proceedings of Machine Learning Research},
  volume    = {270},
  pages     = {2049--2060},
  publisher = {PMLR},
  year      = {2025}
}

@inproceedings{qiao2025opennav,
  title     = {Open-Nav: Exploring Zero-Shot Vision-and-Language Navigation in Continuous Environment with Open-Source LLMs},
  author    = {Qiao, Yanyuan and Lyu, Wenqi and Wang, Hui and Wang, Zixu and Li, Zerui and Zhang, Yuan and Tan, Mingkui and Wu, Qi},
  booktitle = {2025 IEEE International Conference on Robotics and Automation (ICRA)},
  pages     = {6710--6717},
  year      = {2025}
}

@inproceedings{shi2025smartway,
  title     = {{SmartWay}: Enhanced Waypoint Prediction and Backtracking for Zero-Shot Vision-and-Language Navigation},
  author    = {Shi, Xiangyu and Li, Zerui and Lyu, Wenqi and Xia, Jiatong and Dayoub, Feras and Qiao, Yanyuan and Wu, Qi},
  booktitle = {2025 IEEE/RSJ International Conference on Intelligent Robots and Systems (IROS)},
  pages     = {16923--16930},
  year      = {2025},
  doi       = {10.1109/IROS60139.2025.11246147}
}

@inproceedings{zhang2024navid,
  title     = {{NaVid}: Video-Based VLM Plans the Next Step for Vision-and-Language Navigation},
  author    = {Zhang, Jiazhao and Wang, Kunyu and Xu, Rongtao and Zhou, Gengze and Hong, Yicong and Fang, Xiaomeng and Wu, Qi and Zhang, Zhizheng and Wang, He},
  booktitle = {Proceedings of Robotics: Science and Systems},
  year      = {2024},
  doi       = {10.15607/RSS.2024.XX.079}
}

@inproceedings{cheng2025navila,
  title     = {{NaVILA}: Legged Robot Vision-Language-Action Model for Navigation},
  author    = {Cheng, An-Chieh and Ji, Yandong and Yang, Zhaojing and Gongye, Zaitian and Zou, Xueyan and Kautz, Jan and Biyik, Erdem and Yin, Hongxu and Liu, Sifei and Wang, Xiaolong},
  booktitle = {Proceedings of Robotics: Science and Systems},
  year      = {2025},
  doi       = {10.15607/RSS.2025.XXI.018}
}

@inproceedings{li2024havln,
  title     = {Human-Aware Vision-and-Language Navigation: Bridging Simulation to Reality with Dynamic Human Interactions},
  author    = {Li, Heng and Li, Minghan and Cheng, Zhi-Qi and Dong, Yifei and Zhou, Yuxuan and He, Jun-Yan and Dai, Qi and Mitamura, Teruko and Hauptmann, Alexander G.},
  booktitle = {Advances in Neural Information Processing Systems (NeurIPS)},
  year      = {2024},
  doi       = {10.52202/079017-3795}
}

@misc{dong2026havln2,
  title         = {{HA-VLN 2.0}: An Open Benchmark and Leaderboard for Human-Aware Navigation in Discrete and Continuous Environments with Dynamic Multi-Human Interactions},
  author        = {Dong, Yifei and Wu, Fengyi and He, Qi and Kong, Lingdong and Li, Heng and Li, Minghan and Cheng, Zebang and Zhou, Yuxuan and Sun, Jingdong and Dai, Qi and Hauptmann, Alexander G. and Cheng, Zhi-Qi},
  year          = {2026},
  eprint        = {2503.14229},
  archivePrefix = {arXiv},
  primaryClass  = {cs.AI}
}

@misc{xu2026hcsg,
  title         = {{HCSG}: Human-Centric Semantic-Geometric Reasoning for Vision-Language Navigation},
  author        = {Xu, Haoxuan and Li, Tianfu and Chen, Wenbo and Liu, Yi and Wu, Jin and Lei, Huashuo and Lou, Yunfan and Wang, Lujia and Wang, Hesheng and Li, Haoang},
  year          = {2026},
  eprint        = {2605.13321},
  archivePrefix = {arXiv},
  primaryClass  = {cs.RO}
}

@inproceedings{chen2026socialnav,
  title     = {{SocialNav}: Training Human-Inspired Foundation Model for Socially-Aware Embodied Navigation},
  author    = {Chen, Ziyi and Guo, Yingnan and Chu, Zedong and Luo, Minghua and Shen, Yanfen and Sun, Mingchao and Hu, Junjun and Xie, Shichao and Kuan, Yang and Shi, Pei and Gu, Zhining and Liu, Lu and Han, Honglin and Wu, Xiaolong and Xu, Mu and Zhang, Yu},
  booktitle = {Proceedings of the IEEE/CVF Conference on Computer Vision and Pattern Recognition (CVPR)},
  pages     = {28796--28806},
  year      = {2026}
}

@article{singamaneni2024survey,
  title   = {A Survey on Socially Aware Robot Navigation: Taxonomy and Future Challenges},
  author  = {Singamaneni, Phani Teja and Bachiller-Burgos, Pilar and Manso, Luis J. and Garrell, Ana{\"\i}s and Sanfeliu, Alberto and Spalanzani, Anne and Alami, Rachid},
  journal = {The International Journal of Robotics Research},
  volume  = {43},
  number  = {10},
  pages   = {1533--1572},
  year    = {2024},
  doi     = {10.1177/02783649241230562}
}

@article{samavi2025sicnav,
  title   = {{SICNav}: Safe and Interactive Crowd Navigation Using Model Predictive Control and Bilevel Optimization},
  author  = {Samavi, Sepehr and Han, James R. and Shkurti, Florian and Schoellig, Angela P.},
  journal = {IEEE Transactions on Robotics},
  volume  = {41},
  pages   = {801--818},
  year    = {2025},
  doi     = {10.1109/TRO.2024.3484634}
}

@article{samavi2025sicnavdiffusion,
  title   = {{SICNav-Diffusion}: Safe and Interactive Crowd Navigation With Diffusion Trajectory Predictions},
  author  = {Samavi, Sepehr and Lem, Anthony and Sato, Fumiaki and Chen, Sirui and Gu, Qiao and Yano, Keijiro and Schoellig, Angela P. and Shkurti, Florian},
  journal = {IEEE Robotics and Automation Letters},
  volume  = {10},
  number  = {9},
  pages   = {8738--8745},
  year    = {2025},
  doi     = {10.1109/LRA.2025.3585713}
}

@inproceedings{mohamed2020socialstgcnn,
  title     = {Social-STGCNN: A Social Spatio-Temporal Graph Convolutional Neural Network for Human Trajectory Prediction},
  author    = {Mohamed, Abduallah and Qian, Kun and Elhoseiny, Mohamed and Claudel, Christian},
  booktitle = {Proceedings of the IEEE/CVF Conference on Computer Vision and Pattern Recognition (CVPR)},
  pages     = {14424--14432},
  year      = {2020}
}

@inproceedings{salzmann2020trajectronpp,
  title     = {{Trajectron++}: Dynamically-Feasible Trajectory Forecasting with Heterogeneous Data},
  author    = {Salzmann, Tim and Ivanovic, Boris and Chakravarty, Punarjay and Pavone, Marco},
  booktitle = {Proceedings of the European Conference on Computer Vision (ECCV)},
  pages     = {683--700},
  year      = {2020},
  doi       = {10.1007/978-3-030-58523-5_40}
}

@inproceedings{mao2023led,
  title     = {Leapfrog Diffusion Model for Stochastic Trajectory Prediction},
  author    = {Mao, Weibo and Xu, Chenxin and Zhu, Qi and Chen, Siheng and Wang, Yanfeng},
  booktitle = {Proceedings of the IEEE/CVF Conference on Computer Vision and Pattern Recognition (CVPR)},
  pages     = {5517--5526},
  year      = {2023}
}

@inproceedings{bae2024singulartrajectory,
  title     = {{SingularTrajectory}: Universal Trajectory Predictor Using Diffusion Model},
  author    = {Bae, Inhwan and Park, Young-Jae and Jeon, Hae-Gon},
  booktitle = {Proceedings of the IEEE/CVF Conference on Computer Vision and Pattern Recognition (CVPR)},
  pages     = {17890--17901},
  year      = {2024}
}

\end{document}